\documentclass[a4paper, 10pt, twocolumn, twoside]{article}

\usepackage{ISARC}
\usepackage{booktabs}
\usepackage{array}
\usepackage{xcolor}
\usepackage[table]{xcolor}

\newcommand{\twoline}[2]{\begin{tabular}[b]{@{}c@{}}#1\\#2\end{tabular}}

\newcommand{\ours}{VF-Anchors}
\newcommand{\pchoice}{role-choice}

\begin{document}

\linespread{0.5}

\title{Visuo-Functional Semantic Anchors for Cross-Category Grasp Region Transfer between Construction Hand Tools}


\author{Yifan Wang$^{1}$, Weiming Zhi$^{1}$ and Xiaoshan Zhou$^{2}$}

\affiliation{
$^{1}$School of Computer Science, Faculty of Engineering,
The University of Sydney, NSW 2006, Australia\\
$^{2}$School of Project Management, Faculty of Engineering,
The University of Sydney, NSW 2006, Australia
}

\maketitle
\thispagestyle{fancy}
\pagestyle{fancy}

\begin{abstract}
Being able to use construction tools is critical for dexterous robotic assistance. Recognising the correct part to grasp is the first step. To avoid manually annotating the grasp region of every tool, this study establishes correspondences between objects that differ in geometry and appearance but share functional roles so that manipulation knowledge can be transferred. Building upon visual--geometric correspondence (parts look alike) in SemAnCorr, we propose visuo-functional semantic anchors (VF-Anchors), which incorporate functional semantics (parts do the same job) by querying a vision-language model (Qwen3-VL-4B) about the functional role of each tool part (segmented by SigLIP2 from 5000 surface points). We evaluated our method on five categories of construction hand tools (hammer, pliers, screwdriver, trowel and wrench) and five categories of household and power tools (392 ordered pairs). We found that adding functional semantics can effectively overcome handle mismatches driven by geometric similarity in existing methods (e.g., from pliers to a trowel, with area-weighted region accuracy improving from 0.00 to 0.81). Learned affordance features from GREAT do not help. Challenges remain in establishing one-to-none and one-to-many functional correspondences (e.g., one handle of a screwdriver corresponding to two handles of pliers). On a robot arm, grasps planned with VF-Anchors succeeded in 12/12 trials, against 3/12 for SemAnCorr. For stable grasping, physical properties such as the center of mass must also be considered when selecting the grasp location within the handle region.
\end{abstract}


\section{Introduction}
\label{sec:intro}
To enable more dexterous robotic assistance on construction sites, equipping robots with the ability to use construction tools is an important step forward. The first step towards using a tool is to grasp it appropriately. Before considering grasp kinematics, identifying where to grasp a tool remains a fundamental challenge \cite{kuo2025handover}. Manually annotating grasp regions for every tool would be time-consuming, as even tools within the same category can vary considerably in geometry and appearance due to differences in brands, dimensions, and handle materials.

This study explores an alternative approach: whether grasp regions annotated on one object can be transferred to another, thereby enabling the transfer of manipulation knowledge. This requires establishing correspondences between objects that differ in geometry and visual appearance but share functional roles. Once 3D correspondences between a labelled source object and a new target object are established, any per-point annotation, including grasp region labels, can be transferred.

\begin{figure}[!htb]
\centering
\includegraphics[width=\columnwidth]{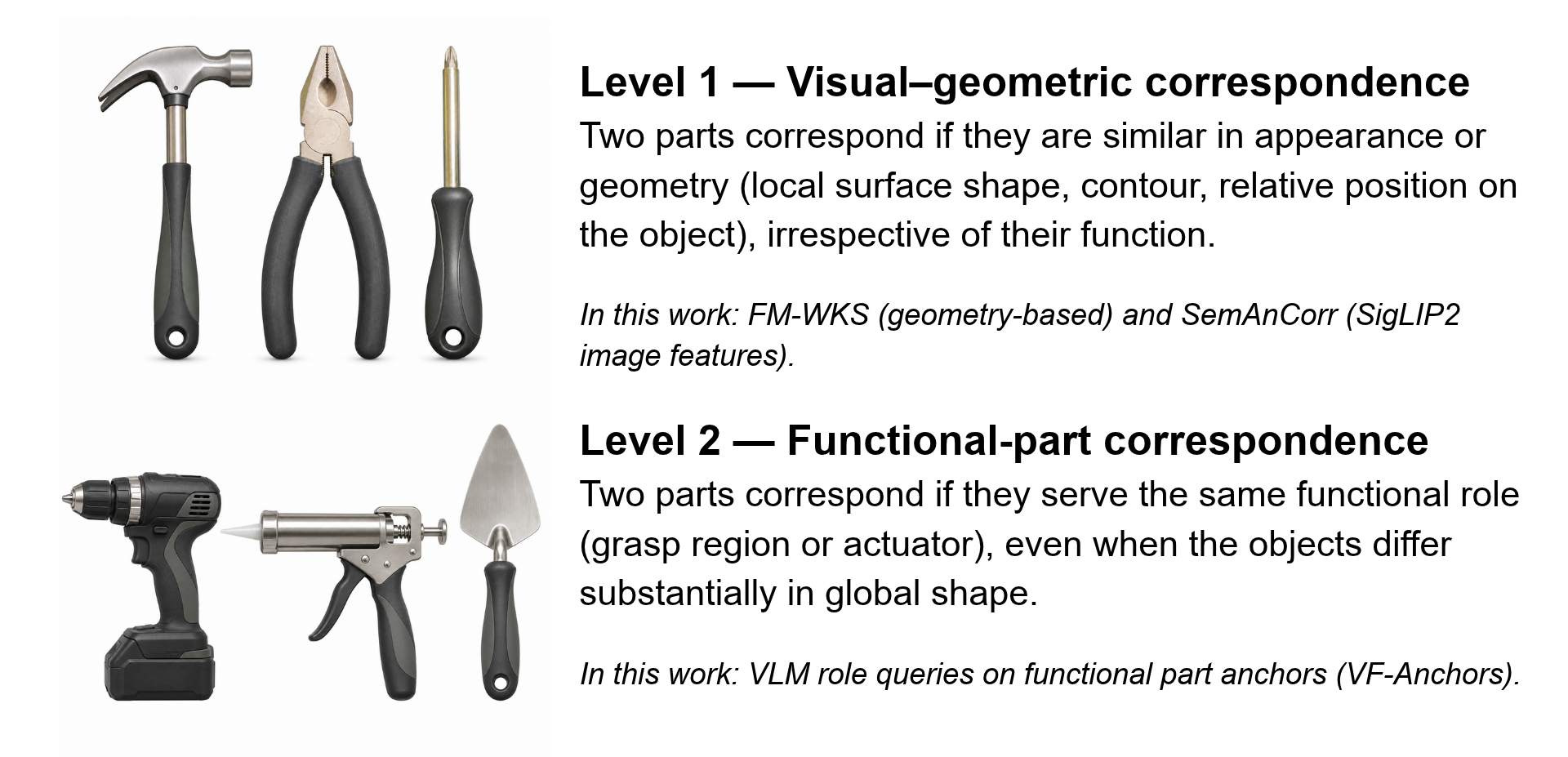}
\caption{Two levels of correspondence between tool parts, and where each appears in this paper.}
\label{fig:levels}
\end{figure}

Based on the literature, we distinguish two levels of correspondence (Figure~\ref{fig:levels}). At the \emph{visual--geometric} level (Level~1), parts correspond because their shape, outline or local geometry look alike. At the \emph{functional-part} level (Level~2), parts correspond because they play the same operational role, such as being held by the hand or acting on the workpiece, even when they look different. Parts with similar visual appearances and geometries may serve different functional roles, and vice versa.

Current training-free dense correspondence works at Level~1. Functional maps built from intrinsic descriptors such as the wave kernel signature (WKS) \cite{aubry2011wks} match surface geometry. SemAnCorr \cite{dong2026semancorr} adds semantics by lifting SigLIP2 image features onto the surface, grouping the surface into parts, and pinning the functional map on parts whose image features match. It reports 90.8\% semantic accuracy on a PartNet-Mobility benchmark made up mostly of same-category pairs. Across categories, however, visual and geometric similarity can point the wrong way. Between pliers and a trowel, for example, the wide handles of the pliers resemble the wide blade of the trowel more than its narrow handle, so SemAnCorr transfers the grasp region onto the blade and scores 0.00 (Figure~\ref{fig:descriptors}). Affordance features learned from everyday objects do not fix this either. GREAT \cite{shao2025great} predicts affordance maps on point clouds, but its handle maps reached an aIoU of at most 0.16 on our tools, even with each tool rotated into the best of four poses, and using its features as anchors gives the same reversed handle--working part correspondence.

We therefore add explicit functional-role reasoning at Level~2. A small vision-language model (VLM) is shown each part of an object and asked whether the part is held by the hand, acts on the workpiece, or neither. The answer probabilities form a functional semantic descriptor that is appended to the visual-semantic embedding. Because the anchors combine Level~1 visual features with Level~2 functional roles, we call them visuo-functional semantic anchors (\ours). The method needs no training and no tool-specific data. 

We test the method on two object sets (Figure~\ref{fig:objects}). The first contains five construction hand tools (hammer, pliers, screwdriver, trowel and wrench). The second contains five household and power tools (kettle, mug, spray can, power drill and hand saw), which are more heterogeneous in shape and in functional layout. Each category has three instances. All ordered pairs within each set give $15\times14=210$ pairs for the tools and $14\times13=182$ pairs for the second set, after one spray can was excluded, and thus 392 pairs in total. We compare \ours{} with a geometry-only functional map (FM-WKS), SemAnCorr, SemAnCorr whose part embedding is augmented with GREAT affordance features, and oracle anchors constructed using ground-truth functional role labels. We further conduct real-world robotic grasp experiments to investigate how functional correspondence affects grasp planning and execution on physical construction hand tools.

\section{Method}
\label{sec:method}

\begin{figure*}[!htb]
\centering
\includegraphics[width=\textwidth]{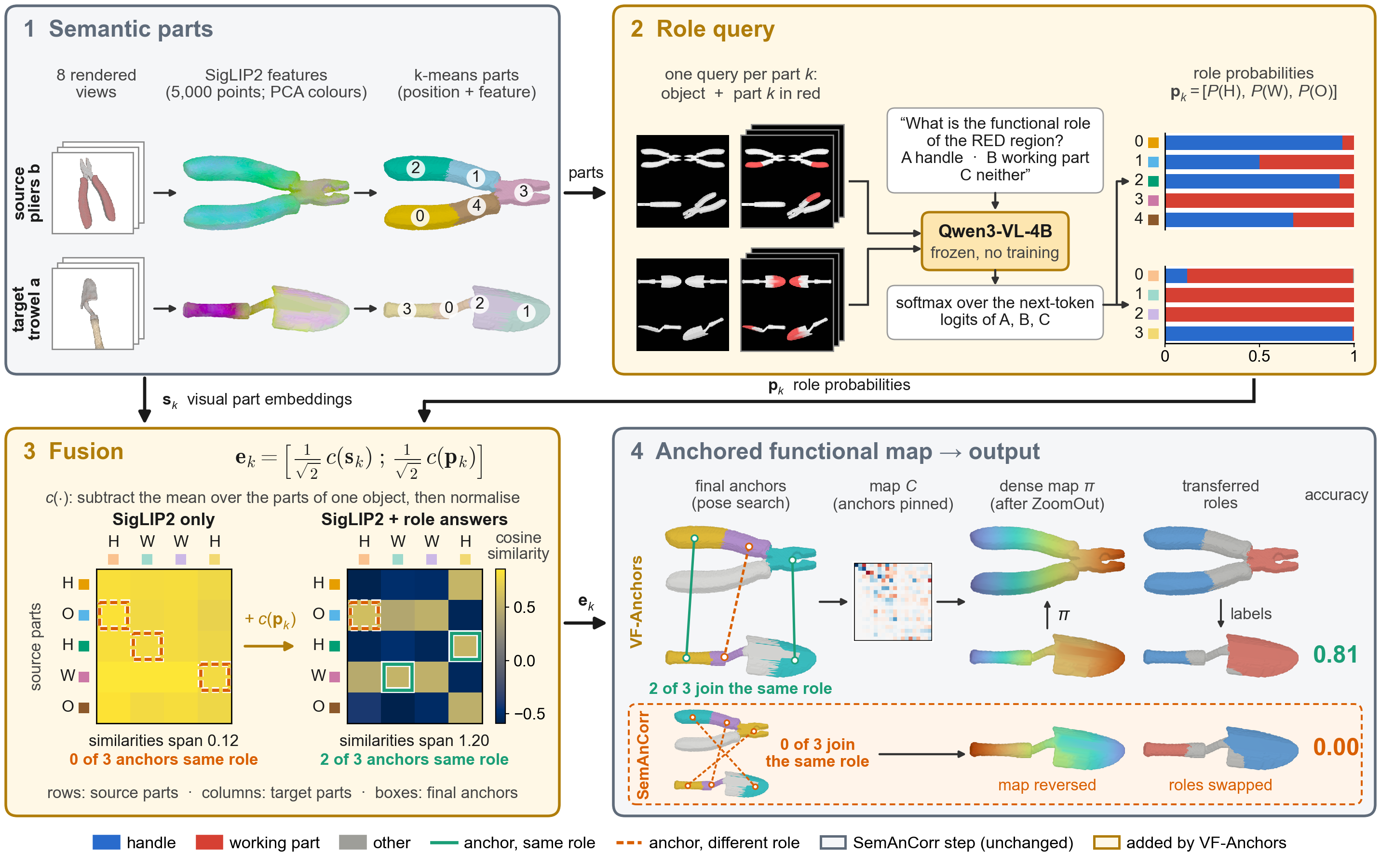}
\caption{Overview of \ours{} on pliers~b $\rightarrow$ trowel~a (seed~0). Gold boxes are the steps added to SemAnCorr; grey boxes are unchanged.
(1) SigLIP2 features on 5,000 surface points are clustered into parts.
(2) For each part, Qwen3-VL-4B sees the object with the part in red and chooses handle, working part or neither, giving $\mathbf{p}_k$.
(3) Fusion (Equation~\ref{eq:fusion}). The matrices show the cosine similarity between source parts (rows) and target parts (columns) on one colour scale. With SigLIP2 alone the part similarities span 0.12 and none of the three final anchors (boxed) joins parts of the same role; with the functional semantics they span 1.20 and two of three do.
(4) The anchors are pinned in the functional map $C$, and every target point inherits the role of its matched source point. The accuracy is 0.81, against 0.00 for SemAnCorr (dashed box), which reverses the handle--working part correspondence.}
\label{fig:workflow}
\label{fig:descriptors}
\end{figure*}

Let $S$ be a source mesh whose surface is labelled with roles $r_S(u)\in\{H,W,O\}$ (handle, working part, other) and let $T$ be an unlabelled target mesh. We seek a point-to-point map $\pi:V_T\rightarrow V_S$ from target vertices to source vertices, so that every target vertex $v$ inherits the role $r_S(\pi(v))$. Figure~\ref{fig:workflow} details the pipeline for one pair.

\subsection{Geometric and Visual-Semantic Correspondence}
\label{sec:fmaps}
For the geometric and visual semantic features, we inherited the pipeline from SemAnCorr \cite{dong2026semancorr} (Figure~\ref{fig:workflow}, steps 1 and 4). SigLIP2 patch features are extracted from eight rendered views and projected onto 5,000 surface points. These points are clustered using $k$-means based on their spatial positions and PCA-reduced visual features. After splitting disconnected pieces within each cluster, four to six parts are obtained for each object, each with the mean feature $\mathbf{s}_k$ of its points as the visual-semantic embedding. 
Before anchor selection, the mean embedding of each object is subtracted from its part embeddings. Three initial anchor pairs of similar parts, chosen greedily by a bilateral margin, seed a rigid pose search from 24 random rotations. The score weights Chamfer-based geometric similarity with 0.9 and the cosine similarity of the visual part embeddings with 0.3. Three final anchor pairs are selected to estimate a functional map $C$ between the Laplace--Beltrami eigenbases of the source and target surfaces, which is further refined by boundary-aware ZoomOut to obtain dense point-to-point correspondence.

\subsection{Functional Semantic Descriptors}
\label{sec:descriptors}
For every part $k$ we render two images, each a $2\times2$ grid of views (front, back, top and an oblique view) in the object's principal-axis frame, the first with the object in grey and the second with part $k$ in red (Figure~\ref{fig:workflow}, step 2). Both go to Qwen3-VL-4B-Instruct with the \emph{\pchoice{}} prompt:

\begin{quote}\small
Image 1 shows \{object\} from four viewpoints. Image 2 shows the same four views with one region painted RED. What is the functional role of the RED region when the object is used?
A. handle: it is held by the person's hand
B. working part: it touches and acts on the workpiece, material or target
C. neither (a joint, pivot, decoration or an end that is neither held nor used)
Answer with a single letter: A, B or C.
\end{quote}

\noindent Here \{object\} is the category name, such as ``a hammer''. For the second object set, option B also covers a part that ``holds, pours or sprays the contents'' and option C lists housings and bases. A softmax over the next-token logits of the letters A, B and C gives $\mathbf{p}_k=[P(H),P(W),P(O)]$. We keep these probabilities because the hard answers are biased. The model rarely answers C and often calls a handle a working part; its hard answers are correct on only 63\% of parts. The probabilities rank the parts of an object better. On the two object sets described in Section~\ref{sec:data},  the part with the larger $P(H)-P(W)$ is the handle in 95.7\% and 94.6\% of handle/working part pairs, respectively.

Let $c(\cdot)$ subtract the mean over the parts of one object and divide each row by its norm, which keeps this ranking and removes the bias shared by the parts of an object. The part embedding passed to SemAnCorr is

\begin{equation}
\mathbf{e}_k=\left[\sqrt{1/2}\;c(\mathbf{s}_k)\,;\;\sqrt{1/2}\;c(\mathbf{p}_k)\right],
\label{eq:fusion}
\end{equation}

\noindent so that the visual (Level~1) and the functional (Level~2) halves count equally in the cosine similarity. Nothing else inside SemAnCorr changes. The model is queried once per part, and the descriptors of an object are computed once and reused for every pair that contains it.

For elongated targets (principal-axis spread ratio $\geq 2$), we mirror the transferred roles about the long-axis midpoint if surface agreement with VLM-predicted roles improves by at least 0.10. Targets without a part answered as a handle are left unchanged.

\section{Experiments}
\label{sec:setup}

\subsection{Object Dataset}
\label{sec:data}
\begin{figure}[!htb]
\centering
\includegraphics[width=\columnwidth]{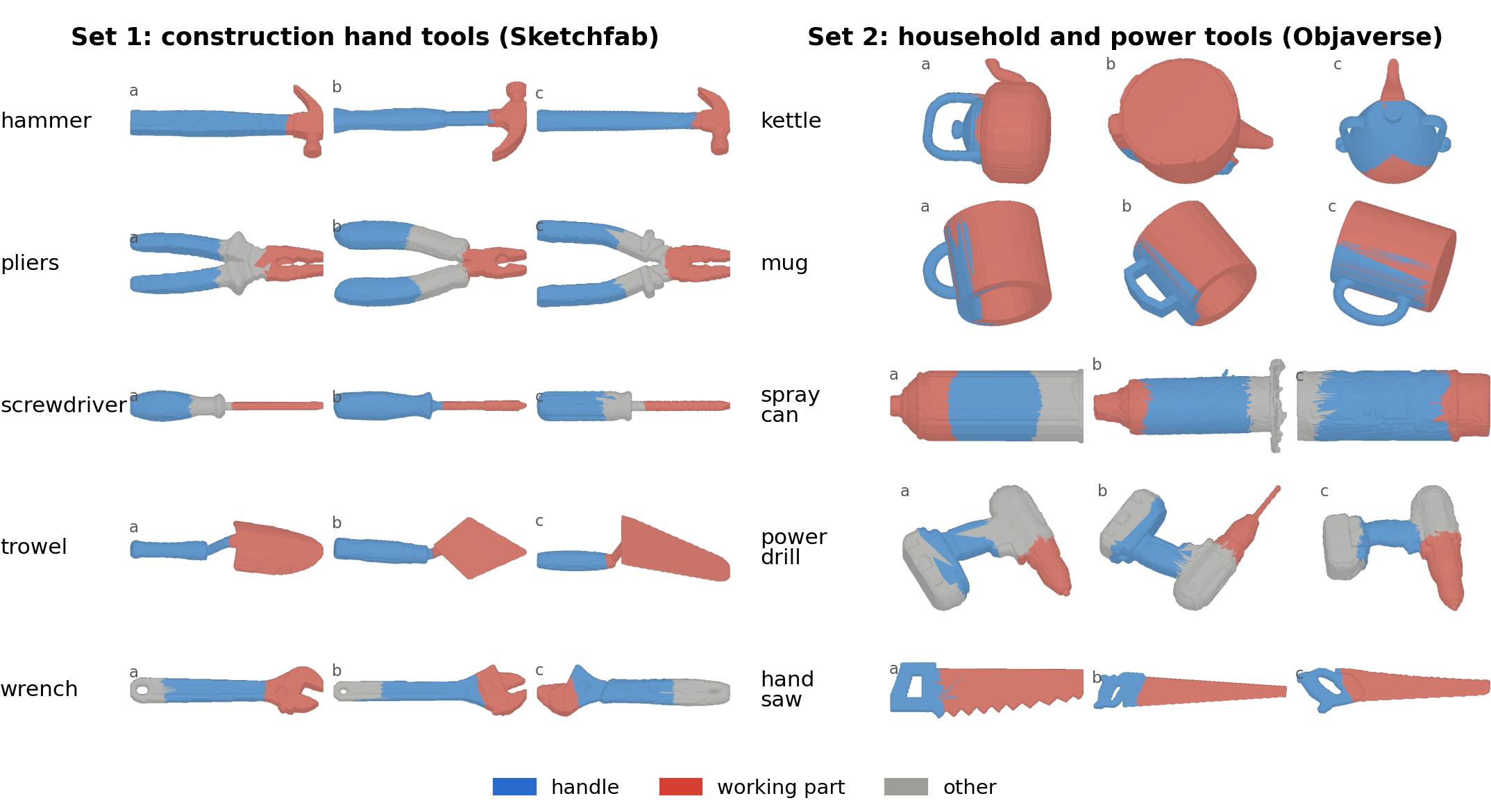}
\caption{The two object sets, three instances per category, coloured by the ground-truth part roles.}
\label{fig:objects}
\end{figure}

We use two object sets with three instances per category (Figure~\ref{fig:objects}). The first holds five construction hand tools (hammer, pliers, screwdriver, trowel, wrench) from Sketchfab (CC BY 4.0), the second five more heterogeneous household and power tools (kettle, mug, spray can, power drill, hand saw) from Objaverse \cite{deitke2023objaverse}. Every mesh was rebuilt as a single connected surface by voxelisation (160 voxels along the longest axis), marching cubes and light Taubin smoothing, and split into parts with the SemAnCorr defaults (SigLIP2 base model, four $k$-means clusters, spatial weight 0.75). Each part was labelled handle (H), working part (W), other (O) or excluded, from renders of the part on the object. A part that contains the whole handle is H even if it also holds some of the body, because the segmentation often merges a handle with its neighbour. Container bodies are W; pivots, ferrules, the ring end of a combination wrench and the handle end of an adjustable wrench are O. All labels were set or checked by one author.

\subsection{Accuracy Metric}
\label{sec:protocol}
We evaluated grasp region transfer in both directions for all cross-category object pairs and all pairs of different instances within the same category. A match at target vertex $v$ is correct if $r_S(\pi(v))=r_T(v)$. SemAnCorr counts correct vertices, but mesh density varies a lot after decimation; on one mug the handle covers 22\% of the surface but holds 52\% of the vertices. We therefore weight each vertex by one third of the area of its incident triangles,

\begin{equation}
\mathrm{acc}=\frac{\sum_{v}a_v\,[\,r_S(\pi(v))=r_T(v)\,]}{\sum_{v}a_v},
\label{eq:metric}
\end{equation}

\noindent summing over target vertices with a known role. This is the share of target surface whose matched source point has the right role. We call a correspondence reversed when mirroring its transferred roles about the middle of the target's long axis raises its accuracy by at least 0.3.

\subsection{Baselines}
We chose representative and state-of-the-art methods in dense object correspondence as baselines. All methods use the same meshes, part segmentation and Laplace--Beltrami bases. \emph{FM-WKS} computes a functional map from WKS descriptors alone, without parts or anchors, using the standard settings of the pyFM library (35 eigenfunctions, 100 WKS descriptors subsampled every fifth, ZoomOut for 15 iterations). It is the Level~1 baseline that uses geometry only. \emph{SemAnCorr} uses SigLIP2 to extract visual semantics for part embeddings. \emph{SemAnCorr + GREAT} leverages open-vocabulary 3D object affordance features extracted by GREAT (512 dimensions per point) averaged over each part. Since the authors of GREAT have not released trained weights, we trained GREAT on the seen split of PIADv2 with the official code (37.2 aIoU achieved against 38.0 reported) and computed its features for our tools. \emph{Oracle} anchors use a one-hot vector of the manually annotated ground-truth part role labels, and thus serve as an upper limit for part anchoring performance.

\subsection{Robotic Grasp Experiments}
\label{sec:robot}

\begin{figure}[!htb]
\centering
\includegraphics[width=\columnwidth]{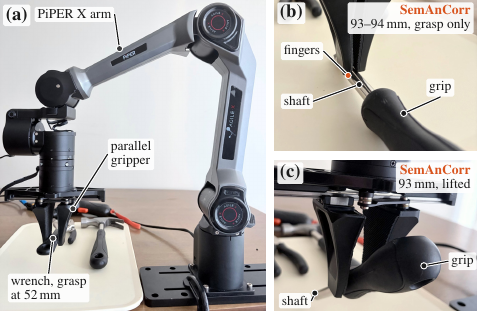}
\caption{Grasps on the physical tools. (a) Set-up: the PiPER X arm closes its parallel gripper on the adjustable wrench at the grasp transferred from hammer~a, 52~mm from the end of the handle. (b) SemAnCorr on the screwdriver, transferred from trowel: the grasp is planned 1 to 2~mm inside the end of the grip (93 to 94~mm from the butt), and the fingers close past it (95 to 100~mm in the three trials). (c) A SemAnCorr grasp at 93~mm, lifted with a gripping force of 2~N. It lies near the centre of mass, and the tool stays in the gripper.}
\label{fig:robot}
\end{figure}

We tested transferred grasps on four physical tools: a Phillips screwdriver (180~mm long), pliers (150~mm), an adjustable wrench (150~mm) and a hammer (250~mm). We built a 3D mesh of each tool scanned by iPhone 17 Pro, scaled it to the measured length and processed it like the object sets. An AgileX PiPER X arm with six joints was used to grasp each tool from above with a parallel gripper that opens up to 100~mm.  The tool lay taped flat on a table, with its grasp point 27 to 30~cm from the base of the robotic arm (Figure~\ref{fig:robot}a). Without using a camera, we located each tool by touching its two ends with the gripper fingertips. The table height was calibrated by lowering the fingertips until they contacted a sheet of paper placed on the table. The grasp location is planned from the transferred roles alone, at the midpoint of the longest stretch along the tool axis that is mostly labelled as the handle. 

During grasp execution, inverse kinematics was used to compute the joint configurations required to position the open gripper above the planned grasp point. The gripper was then lowered towards the tool in 5~mm increments and closed at the planned grasp point with a force of 1~N, without lifting the tool. If the tool is wider than the maximum gripper opening, the grasp is executed as a hover. A grasp succeeds if its centre lies inside the handle, measured with a tape, at least 10~mm from both ends, and the gripper reports a contact force of at least 0.3~N.

We tested three source--target tool pairs, which were selected from the findings reported in (Section~\ref{sec:reversed}). Two pairs (from pliers to hammer and from trowel to screwdriver) were included to test whether incorrectly matching the handle of one tool to the working part of the other, also exists in grasps on physical tools. The pair (hammer to the wrench) was selected because all methods plan nearly the same grasp point, allowing us to test the grasp execution. The hammer was additionally run in two placements rotated by 180$^\circ$, with each condition three times per placement, resulting in a total of 12 trials per method, as reported in Table~\ref{tab:robot}.
\section{Results}
\label{sec:robotresults}
\subsection{Cross-Category Transfer}
\label{sec:results}

Table~\ref{tab:main} presents the mean area-weighted region accuracy of different methods on the two object sets. On the first set, SigLIP2 anchors improve accuracy from 0.419 to 0.504 compared with FM-WKS ($p=5\times10^{-6}$), suggesting the effectiveness of visual semantics compared to geometry alone; however, this improvement disappears on the second, more heterogeneous set (0.374 vs 0.382, $p=0.59$), as the subjects manifest low visual similarity (like kettle and hand saw). \ours{} raises accuracy on test-1 from 0.504 to 0.599 (Wilcoxon signed-rank test over pairs, $p=5\times10^{-4}$), and on test-2 from 0.374 to 0.509 ($p<10^{-8}$), showing functional semantics can serve as a reliable anchor to match part identity based on their functional roles. GREAT features do not help: they score below SemAnCorr on test-1 (0.485 vs 0.504, $p=0.31$) and do not correct the handle--working part reversal from pliers~b to trowel~a (0.00, against 0.18 for FM-WKS and 0.81 for \ours{}; Figure~\ref{fig:workflow}).

\begin{table}[!htb]
\centering
\caption{Mean area-weighted region accuracy over cross-category pairs (seed 0; number of pairs in brackets). Bold marks the best method other than the oracle.}
\label{tab:main}
\begin{tabular*}{\columnwidth}{@{\extracolsep{\fill}}lccc@{}}
\toprule
Method & \twoline{Dev}{(20)} & \twoline{Test-1}{(160)} & \twoline{Test-2}{(156)}\\
\midrule
FM-WKS & 0.389 & 0.419 & 0.382\\
SemAnCorr & 0.494 & 0.504 & 0.374\\
SemAnCorr + GREAT & 0.566 & 0.485 & --\\
\ours{} (ours) & \textbf{0.665} & \textbf{0.599} & \textbf{0.509}\\
Oracle anchors & 0.769 & 0.708 & 0.656\\
\bottomrule
\end{tabular*}
\end{table}

Within-category pairs show comparable performance between SemAnCorr and \ours{} (0.814 vs 0.869 on test-1 and 0.760 vs 0.780 on test-2, $p\geq0.34$). 

\begin{figure*}[!htb]
\centering
\includegraphics[width=\textwidth]{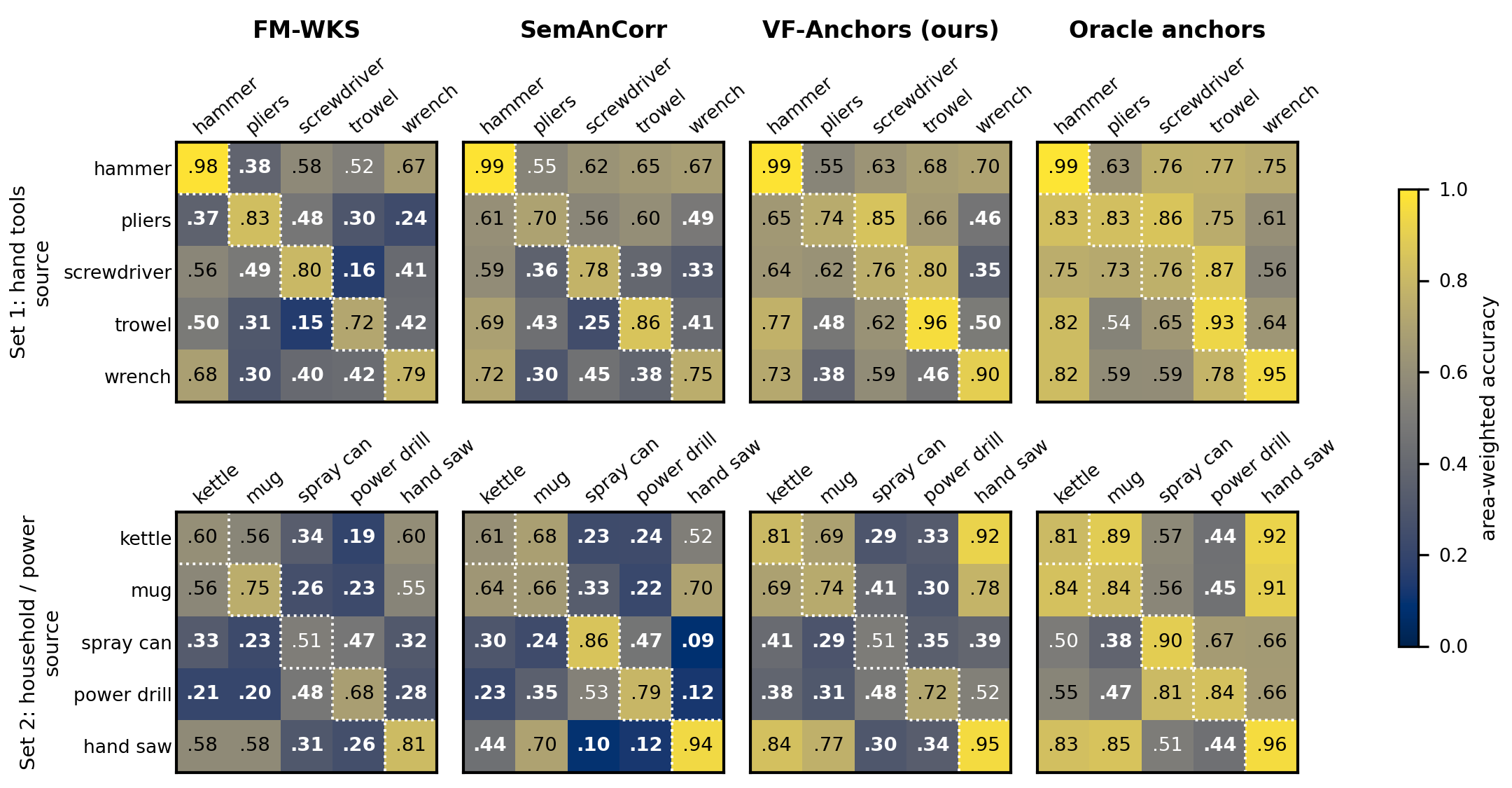}
\caption{Mean area-weighted accuracy for every source (row) $\rightarrow$ target (column) category pair (seed 0; development and test pairs pooled). Dotted diagonal cells are same-category pairs of different instances; bold numbers mark cross-category cells below 0.5.}
\label{fig:failmap}
\end{figure*}

Figure~\ref{fig:failmap} shows the mean correspondence accuracy for each source--target category combination, and helps pinpoint where the methods fail. Among the hand tools, SemAnCorr is weakest between elongated tools whose handle is wide on one object and narrow on the other (like screwdriver and trowel), where FM-WKS is also low, and with wrench or pliers as the target. On the second set, SemAnCorr scores below 0.36 on 12 of the 14 category pairs that involve the drill or the spray can. \ours{} raises nine of the ten tool pairs below 0.5, to between 0.35 and 0.80, while pairs involving the wrench stay the weakest. On the second set, \ours{} boosts every pair among the kettle, mug and saw, while the drill and spray-can remain challenging for every method, including the oracle.

\subsection{Real-World Robotic Grasp Performance}

Table~\ref{tab:robot} presents the results of the real-world grasp trials. SemAnCorr succeeded in only 3/12 trials, failing all trials on the two tool pairs for which it reverses the correspondence map. For the pliers-to-hammer transfer, it planned the hammer grasp on its head, whose width  (105~mm) exceeds the maximum opening of the gripper. On the screwdriver it planned the grasp near the junction between the handle and the shaft, at 93--94~mm from the end of the handle, which is outside the boundary of the handle region (Figure~\ref{fig:robot}b). In contrast, \ours{} correctly transferred the grasp region to the handle of both tools and succeeded in all 12 trials, and so did oracle anchors. 

Over all 43 executed grasps, the joint encoders placed the grasp within 0.4~mm of the planned position along the tool axis (mean 0.14~mm) and within 0.5~mm perpendicular to the tool axis. The failures therefore come from the planned position  and not from the grasp execution.

In addition, we evaluated whether the robotic arm could lift and hold the wrench using the transferred grasp positions. The wrench was lifted  by 50~mm with 2~N. It stayed clear of the table for 3~s in all three trials for SemAnCorr and \ours{} and in two of three for oracle anchors, whose grasp slipped once during the hold.

\begin{table}[!htb]
\centering
\caption{Real-world robotic grasp results, with successes out of trials and the planned grasp locations (mm from the end of the tool handle).}
\label{tab:robot}
\setlength{\tabcolsep}{3pt}
\begin{tabular*}{\columnwidth}{@{\extracolsep{\fill}}lccc@{}}
\toprule
 & SemAnCorr & \ours{} & Oracle\\
\midrule
\rowcolor{gray!15}[0pt][0pt]
\multicolumn{4}{@{}l}{Pliers $\rightarrow$ hammer, handle 0--155~mm}\\
\quad successes & 0/6 & 6/6 & 6/6\\
\quad plan (mm) & 221 & 85 & 85\\
\rowcolor{gray!15}[0pt][0pt]
\multicolumn{4}{@{}l}{Hammer $\rightarrow$ wrench, handle 0--100~mm}\\
\quad successes & 3/3 & 3/3 & 3/3\\
\quad plan (mm) & 52 & 52 & 55\\
\rowcolor{gray!15}[0pt][0pt]
\multicolumn{4}{@{}l}{Trowel $\rightarrow$ screwdriver, handle 0--95~mm}\\
\quad successes & 0/3 & 3/3 & 3/3\\
\quad plan (mm) & 93--94 & 53--55 & 41--42\\
\midrule
Total & 3/12 & 12/12 & 12/12\\
\bottomrule
\end{tabular*}
\end{table}

\section{Discussion of Failure Patterns}
\label{sec:discussion}

\begin{figure*}[!htb]
\centering
\includegraphics[width=\textwidth]{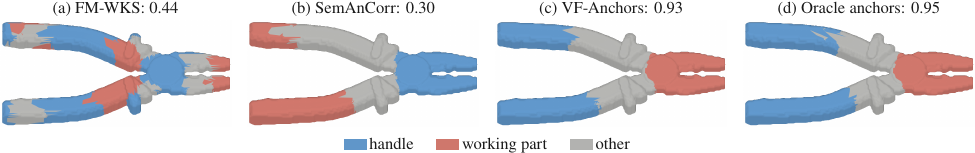}
\caption{Roles transferred from screwdriver~c to pliers~c (seed~0), with the area-weighted accuracy of each method. In the ground truth the outer part of each limb is handle, the inner part with the finger guards is other, and the head is working part. (a) FM-WKS mixes the three roles. (b) SemAnCorr anchors the grip of the screwdriver to the jaws and its shaft to a limb, so the map is reversed. (c) \ours{} anchors parts of the same role and gives both limbs the handle role, as do (d) oracle anchors.}
\label{fig:pliers}
\end{figure*}

\subsection{Handle--Working Part Correspondence Reversal}
\label{sec:reversed}
One of the major failure patterns observed in cross-category correspondence is the correspondence reversal, where the handle of one tool is incorrectly matched to the working part of another tool, and vice versa. SemAnCorr reverses 32 of the 180 cross-category pairs of construction hand tools (17.8\%), with a mean area-weighted region accuracy of only 0.13. Transfers between screwdriver and trowel are the clearest example, with accuracies of 0.39 and 0.25 in both directions. The reversal is made during pose search. SemAnCorr weights geometric similarity three times as heavily as visual semantic similarity (0.9 vs 0.3). Across categories the SigLIP2 similarities can be nearly flat, spanning only 0.12 for pliers~b and trowel~a (Figure~\ref{fig:workflow}, step 3), so shape decides and matches wider ends (two spread-apart handles of the pliers) to wider ends (the blade of the trowel) and narrower ends (the jaws of the pliers) to narrower ends (the handle of the trowel). The resulting incorrect part correspondences are selected as anchors, which further constrain the functional map and propagate the functional mismatches across the entire object surface. In 38 of the 44 reversed maps of both sets, SemAnCorr scores even below FM-WKS (geometry alone), suggesting its visual semantic anchoring does not resolve geometrically induced mismatches and may even exacerbate them.

Incorporating explicit functional semantic information allows \ours{} to distinguish parts according to their operational roles. For the same pliers-to-trowel pair, the spread of the part similarities increases from 0.12 to 1.20, making the semantic term overrule the geometric preference. As a result, handle to handle is matched, and the region accuracy increases to 0.81. \ours{} repairs all 32 reversed maps from SemAnCorr, increasing their mean accuracy from 0.13 to 0.64, compared to 0.77 by oracle anchors. For the remaining 148 non-reversed maps, the accuracy increases slightly from 0.58 to 0.60, indicating that correspondence reversals mostly exist within the construction hand tool set. 

On the second, more heterogeneous object set, \ours{} also corrects all 12 maps reversed by SemAnCorr, increasing their mean accuracy from 0.14 to 0.62. A substantial improvement is observed on the non-reversed maps as well (from 0.39 to 0.50), for example from the kettle to the hand saw, indicating the functional semantic information extends beyond repairing reversals. 

\ours{} itself reverses only one tool map on the hand tool set, from wrench~c to screwdriver~a. On the second object set, \ours{} reverses ten maps, seven of them with the same spray can as the target.

\subsection{Asymmetric Correspondence between Tools with Different Functional Layouts}
\label{sec:pliers}
Pliers (Figure~\ref{fig:pliers}b) are involved in half of the maps reversed by SemAnCorr on construction hand tools (16 of 32, nine with pliers as the target). \ours{} corrects this mismatch, with none of the 72 maps that involve pliers being reversed (Figure~\ref{fig:pliers}c). On the 16 maps that SemAnCorr reverses, \ours{} increases the mean accuracy from 0.12 to 0.52 when pliers are the target and from 0.19 to 0.71 when pliers are the source.

\begin{figure}[!htb]
\centering
\includegraphics[width=\columnwidth]{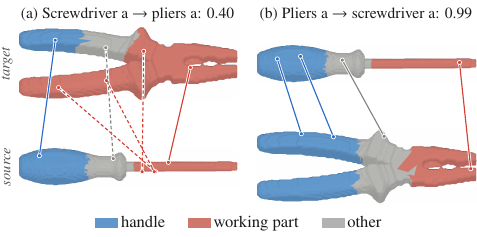}
\caption{Transfer between screwdriver~a and pliers~a with \ours{} (seed~0). Each target (top) is coloured by the roles it receives and each source (bottom) by its ground truth, in which both limbs of the pliers are handle. Lines join matched points and are dashed where the role is wrong. (a) The lower limb and the pivot are matched to the shaft. (b) The screwdriver handle is matched to one limb only. SemAnCorr gives the same accuracies.}
\label{fig:screwpliers}
\end{figure}

The observation that the accuracy is higher with pliers as the source than as the target reveals another failure pattern and limitation of SemAnCorr, when the source and target objects have different numbers of parts serving the same functional role. Pliers emerge as an excellent example. Since the methods establish only one-to-one part correspondence, when transferring from screwdriver~a to pliers~a, only one handle of the pliers is mapped as handle while the other is matched to the shaft of the screwdriver (accuracy = 0.40; Figure~\ref{fig:screwpliers}a). In the opposite direction, the handle of the screwdriver is matched to one handle of the pliers and the other handle is not needed, so the accuracy rises to 0.99 (Figure~\ref{fig:screwpliers}b). Oracle anchors show the same limitation, with accuracy at 0.61 on pliers as the target in maps that SemAnCorr does not reverse, compared to 0.70 on all 148 non-reversed tool pairs.

Such directional asymmetry is not limited to pliers. Every anchored method differs between the two directions of a pair by 0.14 to 0.15 on average, against 0.05 from FM-WKS, and the direction differences of \ours{} and oracle anchors are correlated (Spearman $\rho=0.50$, $p<10^{-10}$). Over all 168 cross-category instance pairs, \ours{} and oracle anchors likewise transfer better from the object with more parts to that with fewer parts, compared to the opposite direction. 
These findings have two implications for robotic manipulation. First, establishing one-to-many or many-to-many functional part correspondences represents the natural next step for improving grasp knowledge transfer between construction tools with different functional layouts. Second, when selecting a labelled source object for cross-category grasp region transfer, objects with richer part structures may provide more manipulation knowledge.

\subsection{From Handle Region to the Center of Mass}
\label{sec:junction}
A current limitation of \ours{} is that correctly identifying the handle region does not necessarily lead to an appropriate grasp location, because the center of mass of the objects must also be considered for stable lifting after the grasp. This explains why evaluation simply based on whether the grasp point is within the correctly mapped handle region may be insufficient. This is particularly manifested in our physical robotic grasp experiments. For example, for the screwdriver we tested, its ground-truth handle region is 0 to 95~mm from the end of the handle. SemAnCorr mistakenly reversed the correspondence mapping from trowel~a, resulting in the shaft of the screwdriver being labelled as the handle (accuracy = 0.22; 0.97 if the correspondence is mirrored along the tool axis). More specifically, SemAnCorr recognizes the shaft and part of the front end of the handle as the handle region (68--118~mm); since every method plans to grasp at the midpoint of the longest continuous stretch identified as the handle, the grasp point it identified is at 93~mm from the end of the handle, which is 2~mm inside the handle boundary. This happened to serve as a good grasp point as it is closer to the center of mass when the robotic arm attempted to lift and hold the screwdriver (two trials succeeded; Figure~\ref{fig:robot}c).

\ours{} recognizes the handle regions of the screwdriver from the transfer correctly (accuracy = 0.98), and accordingly plans the grasp point at 53 to 55~mm from the end of the handle. However, when proceeding to lift and hold, the screwdriver rotated (30~mm away from the centre of mass of the screwdriver, resulting in a gravitational torque about the grasp point) or fell in all five attempts. This implies that in addition to the functional semantics, the physical properties of the objects must also be taken into account when planning robotic grasps, which will be the next step of our study. 

\subsection{Limitations and Future Work}
\label{sec:limits}
First, \ours{} helps only as far as the functional semantics of the parts of the objects are clear. Although \ours{} improves the overall correspondence accuracy, it decreases the accuracy by more than 0.2 compared to SemAnCorr on 19 of the 316 test pairs. Ten of these losses involve the kettle or the mug, for which the VLM calls almost every part a working part (for example, from power drill~b to mug~c, 0.71 to 0.39), and four involve the wrench. Second, although the VLM ranks handle against working part correctly about 95\% of the time, \ours{} closes only 47\% and 48\% of the performance gap between SemAnCorr and oracle anchors on the two object sets, respectively. Potential limiting factors may be our equal weighting of visual and functional semantic descriptors during feature fusion and the geometry-heavy pose search of SemAnCorr. Another challenge arises when certain parts of the target object have no equivalent functional parts in the source object. For example,  the motor and battery of a drill\ have no counterparts in a saw, mug or kettle, and even oracle anchors reach only 0.44 to 0.45 there. Future studies should investigate one-to-none functional correspondence in addition to the one-to-many discussed in Section~\ref{sec:pliers}.

\section{Conclusion}
\label{sec:conclusion}

This study investigates cross-category grasp region transfer by establishing correspondences between object parts that differ in geometry and visual appearance but share functional roles. We propose visuo-functional semantic anchors (\ours{}), a training-free method that integrates visual and functional semantics. Compared with SemAnCorr, \ours{} improves the correspondence accuracy from 0.504 to 0.599 on construction hand tools and from 0.374 to 0.509 on a more heterogeneous object set. No improvement is observed from incorporating learned affordance features extracted from GREAT. The real-world robotic grasp experiments further demonstrate the value of improving handle region correspondence transfer: \ours{} succeeds in all 12 trials, compared with 3 for SemAnCorr.

The improvement on construction hand tools primarily comes from correcting reversed correspondences between handles and working parts when width geometry dominants (like screwdriver and pliers). Limitations still persist in one-to-none or one-to-many correspondence (such as the battery of a power drill, which has no counterpart on a hand saw, and the single handle of a screwdriver against the two handles of pliers). For a stable grasp, the center of mass of objects needs to be further considered to pinpoint the appropriate grasp location within the handle region. Addressing these challenges will contribute to more generalisable robotic manipulation capabilities and enable robots to assist with a wider range of construction tasks using the same hand tools like human workers.

\bibliography{refs}

\end{document}